\documentclass[conference]{IEEEtran}
\IEEEoverridecommandlockouts

\usepackage{stfloats}
\usepackage{placeins}
\usepackage{dsbda-style}
\usepackage{multirow}
\usepackage{float}
\usepackage{todonotes}

\usepackage{booktabs}

\AtBeginDocument{
  \providecommand\BibTeX{{
    \normalfont B\kern-0.5em{\scshape i\kern-0.25em b}\kern-0.8em\TeX}}}

\begin{document}

\title{OWL Consistency Checking with \\ Logical Neural Networks}

\author{\IEEEauthorblockN{Luis Vincent Niederberger}
\IEEEauthorblockA{
\textit{University of Ulm}\\
Ulm, Germany \\
luis.niederberger@uni-ulm.de}
\and
\IEEEauthorblockN{Ansgar Scherp}
\IEEEauthorblockA{
\textit{University of Ulm}\\
Ulm, Germany \\
ansgar.scherp@uni-ulm.de}
}

\maketitle

\begin{abstract}
The Web Ontology Language (OWL) is a Semantic Web language that serves as a framework for Semantic Reasoning. 
One of the challenges when working with OWL is ontology consistency verification. 
In this paper, we review ontology consistency verification in conjunction with Logical Neural Networks (LNNs) and other selected neuro-symbolic approaches to analyse whether they are suited to consistency verification. 
Neuro-symbolic approaches combine the strengths of traditional neural networks with logical reasoning capabilities. 
They utilise a framework that allows for both learning from data and symbolic logic. 
We experiment with the NCBO BioPortal dataset and pipeline introduced in GLaMoR. 
In addition, we modify a synthetic dataset, namely LUBM, following the GLaMoR pipeline. 
The results show that LNNs are much more efficient than established baselines (SVM, Logistic Regression, Language Models) for ontology consistency verification.
On the LUBM100 dataset, neuro-symbolic models perform much better and even match or outperform GLaMoR or ModernBERT.
The LNNs generally do not outperform the standard baseline metrics in terms of accuracy and precision on the NCBO BioPortal.
However, the strong speed-up to training and inference time makes LNNs viable for reasoning on systems where time and computational resources are rather restricted. 
We provide access to the code via 
\url{https://github.com/azureve44/OWLConsistency-Checking-with-Logical-Neural-Networks}.

\end{abstract}

\begin{IEEEkeywords}
Semantic Web, logical neural networks, consistency verification, OWL
\end{IEEEkeywords}

\section{Introduction}
    
Neural networks excel at pattern recognition but struggle with symbolic reasoning tasks such as deduction, explanation, and generalisation under the open-world assumption~\cite{owa}. 
The open-world assumption is the principle that missing information does not imply falsity~\cite{owa}, as in an axiom or rule not known to be true is not automatically considered false. 
An ontology is a formal specification of concepts, entities, and relationships~\cite{ontology-handbook}. 
It provides a structured representation that enables neural networks to perform reasoning and inference. A central requirement for the usefulness of an ontology is its logical consistency. An ontology is considered consistent if no set of axioms and assertions within it leads to a contradiction. For instance, an ontology that defines  \texttt{``All humans are mammals''} and \texttt{``Alice is a human''} but simultaneously asserts \texttt{``Alice is not a mammal''} is inconsistent. Such contradictions are problematic because they invalidate reasoning: in classical logic, an inconsistent system can entail any proposition, rendering the ontology unusable. 
Ontology consistency verification refers to the process of systematically checking an ontology for contradictions. This typically involves detecting unsatisfiable classes, incompatible axioms, or contradictory assertions.
While deep learning models excel at pattern recognition, they struggle with tasks that require symbolic reasoning, such as deduction, generalisation, explanation, and reasoning under the open-world assumption~\cite{owa}, as they rely on fixed, closed datasets.  
An example to illustrate this: 
Consider the following axioms:
\begin{enumerate}
    \item $\forall x \, (\text{Human}(x) \rightarrow \text{Mammal}(x))$
    \item $\forall x \, (\text{Mammal}(x) \rightarrow \text{Vertebrate}(x))$
    \item $\text{Human}(\text{Alice})$
\end{enumerate}
A given deep learning model might learn based on many examples that humans are ``related'' to mammals. 
However, there is no way to inspect and verify that it explicitly understands those given axioms.
Automated reasoners, such as HermiT~\cite{hermit}, which are based on description logics, are commonly employed for this task. 
However, classical reasoners may become computationally expensive when reasoning over large ontologies. Furthermore, ontologies often need to integrate real-world data that may be noisy or incomplete. 
This is where logical neural networks (LNNs) come in, as they can reason over large ontologies by approximating logical inference and enabling fast consistency checks, \eg~\cite{lnn,linn,nlm,ltn}.
LNNs set themselves apart from other neuro-symbolic systems, such as symbolic knowledge distillation, differentiable logic programming, or graph-based reasoning systems. 
Designing a network like this yields interpretable and disentangled representations and supports omnidirectional inference, in which every atom can be deduced from any other atom, as in classical proof theory. 
Furthermore, LNNs propagate bounds on truth values, supporting an open-world assumption~\cite{owa} and introducing a novel loss function that minimises contradictions in the logical formula.
This is done by assigning neurons that support omnidirectional inference, where every atom can be deduced from any other atom, as in classical proofs. 
LNNs ~\cite{lnn} encode logical axioms directly into their neural structure, enabling deterministic and sound reasoning within the modelled logic. 
The goal is to enable neural networks to reason. 
This makes LNNs \cite{lnn} suited to tasks that require both learning and reasoning, where other approaches, like deep learning models, would have difficulties with reasoning problems. 
For example, LNNs have been tested on ontology reasoning benchmarks, e.\,g., the Lehigh University Benchmark~\cite{lubm} with OWL axioms~\cite{lnn}. 
In these settings, LNNs can incorporate axioms and draw logical consequences, unlike deep learning models, which function as black boxes. 
LNNs are deterministic and sound under the represented logic. 
Unlike strict symbolic reasoners, LNNs can tolerate uncertainty and still identify potential inconsistencies probabilistically because they work with the open-world assumption~\cite{owa}. 
LNNs can be trained on examples of consistent and inconsistent ontological fragments. 
This allows them to generalise and predict potential inconsistencies in new or evolving ontologies, even when explicit contradictions are not trivially detectable. 
Additionally, LNNs can be used in tandem with description logic reasoners.
Our research questions are:

\begin{itemize}
    \item RQ~1: Do Logical Neural Networks (LNNs) and other neuro-symbolic models outperform other neural architectures in ontology consistency verification?
    \item RQ~2: How does the performance depend on using a synthetically created reasoning benchmark, LUBM, vs. the NCBO BioPortal gathered from real-world usage? 
\end{itemize}

\section{Related Work}
\label{sec:relatedwork}

\arxivonly{
We analyse various neuro-symbolic architectures and how they deal with ontology reasoning and consistency verification. 
Furthermore, we examine the core of OWL and how it presents information to machines, and lastly, we look at various models that can interact with OWL and record metrics when tasked with consistency verification.
}
\subsection{Logical Neural Networks and Neuro-Symbolic Approaches}
We discuss works that either introduce novel ways to deal with logical consistency or innovate on previous discoveries.
Riegel \etal~\cite{lnn} introduces the model architecture as a whole but also shows how LNNs perform in comparison to symbolic reasoners by comparing benchmark results for the LUBM benchmark to verify soundness and completeness of the reasoning. 
In this benchmark, the LNN achieved perfect performance (100\% recall on LUBM queries) and achieved 100\% precision. 
Furthermore,  this paper deals with how well LNNs handle symbolic knowledge integration at a great scale and whether LNNs can derive correct inferences as logical consistencies.
Fagin \etal~\cite{reasoning} introduce a formal axiom system for fuzzy logics and prove a sound and strongly complete axiomatization covering fuzzy logics and essentially all real-valued logics. 
What sets this work apart is its approach to entailment, in which they used a decision procedure based on linear programming to decide for certain real-valued logics. Since LNNs are a weighted real-valued logical system implemented in neural network form, this means the axiomatization provides provably sound and logical inference for LNNs.
In the work by~Lu \etal~\cite{pdm}, they propose a non-linear programming approach to training LNNs. Effectively, they look at LNN training as a constrained optimisation problem and introduce a framework that leverages primal–dual methods to handle the nonlinear logical constraints, with theoretical convergence to KKT points \cite{kkt}, indicating optimal conditions for the optimisation. 
Convergence to a KKT point means the model achieves a locally optimal fit while respecting its logical constraints.
Finally, Sen \etal~\cite{kbc} show that an LNN-based approach combined with graph-theory-based extensions to learning rules for knowledge base completion (KBC) leads to significant improvements over state-of-the-art rule-based KBC methods. Specifically, their best-performing model, PB-LNN (Path-Based LNN) outperformed RNNLogic ~\cite{RNN} and other models like RotatE, Complex, CP-N3, and ComplEx-N3 on the Kinship~\cite{kinship} and UMLS~\cite{umls} datasets.

Neural Logic Networks (NLNs)~\cite{nln} build a computational graph dynamically based on input logical expressions. 
It learns basic logical operations (AND, OR, NOT) as neural modules, enabling propositional-logic reasoning via the network structure. 
Empirical results on simulated logical equation tasks and real-world recommendation systems demonstrate significant performance gains over state-of-the-art models.
Logic-Integrated Neural Networks (LINN)~\cite{linn} implements many of the same principles as NLN, including logical expressions, vector embeddings of logic variables, neural modules for basic logic operations, and logic regularizers to shape the behaviour of those modules. 
They inherit many architectural properties from NLNs but place a stronger emphasis on practical tasks, more refined logic regularizers and performance when handling sparse data.
As LINNs~\cite{linn} represent an improved version of NLNs, we will henceforth use LINNs to serve as a representative for their shared approach to neuro-symbolic learning.
Neural Logic Machines (NLMs)~\cite{nlm} are a hybrid neural-symbolic architecture for inductive learning and logical reasoning over relational structures. 
After training on small-scale tasks (\eg sorting arrays, family relations), NLMs are capable of generalising to significantly larger instances, achieving perfect generalisation on tasks like sorting and pathfinding.
Logic Tensor Networks (LTNs)~\cite{ltn} integrate neural learning and reasoning through a framework called Real Logic, a many-valued first-order logic where formulas take truth values in [0, 1]. LTNs support diverse tasks, e.\,g. clustering, multi-label classification, relational learning, query answering, semi-supervised learning, and regression.

\subsection{Web Ontology Language (OWL)}
Antoniou \etal~\cite{intro_owl} provide a comprehensive and formal overview of OWL and related ontology languages, explaining their foundational principles and role in enabling machine-processable knowledge integration.
It serves as a cornerstone of Semantic Web knowledge representation, offering expressive, formally defined constructs beyond Resource Description Framework (RDF) ~\cite{rdf} and RDF Schema (RDFS) ~\cite{rdfs}.
The Resource Description Framework (RDF) is a foundational W3C standard designed to enable machine-readable data exchange across the Web \cite{rdf}. 
It models information as a collection of triples—each comprising a subject, predicate, and object—that form a directed, labelled graph.
It uses URIs to identify resources and predicates and enables a seamless integration of datasets.
RDFS builds upon RDF by introducing a vocabulary for defining classes, properties, and schema-level relationships. 
It allows specifying things like \texttt{rdfs:Class} and class hierarchies with \texttt{rdfs:subClassOf}, 
\texttt{rdfs:Property} and \texttt{rdfs:subPropertyOf}, and associating with the properties \texttt{rdfs:domain} and \texttt{rdfs:range} the subject and object classes~\cite{rdf,rdfs}.

\subsection{Classical and Machine Learning Reasoning on OWL}

Classical OWL reasoners employ tableau-based algorithms to perform reasoning tasks such as ontology consistency verification
~\cite{ontology-handbook}. 
Hermit~\cite{hermit} is a reasoner that is fully compliant with the OWL 2 Direct Semantics. Based on the hypertableau calculus, it supports a wide range of standard and novel optimisations that improve the performance of reasoning on real-world ontologies. 
HermiT supports several specialised reasoning services, such as class and property classification, as well as a range of features outside the OWL 2 standard, such as DL-safe rules, SPARQL queries, and description graphs.
However, reasoning over expressive OWL dialects is computationally demanding with worst-case complexity N2-EXPTIME ~\cite{owl_reasoning}. 
Large or complex ontologies can therefore cause excessive computational load, timeouts, or memory exhaustion, highlighting scalability issues ~\cite{owl_reasoning_large}.

Mücke and Scherp~\cite{glamor} examined an adaptation of the  Graph Language Model (GLM) for reasoning on OWL ontologies.
Their results show that the GLM outperforms all baseline models, achieving 95\% accuracy while being 20 times faster than classical reasoners. 
They trained several models to evaluate their performance in consistency checking and found that GLMs, particularly those trained in the global setting with graph-wide positional encoding, outperformed local counterparts as well as embedding-based models like PRODIGY~\cite{prodigy}, logistic regression \cite{lr}, random forest, decision trees, SVM~\cite{svm}, and Naive Bayes. 
Specifically, they reported that their gGLM-base model got a score of 95.13 in accuracy (best in category), a 96.10 in precision (best in category), and a 94.17 (second-best in category) in recall.

ModernBERT~\cite{mbert} is an enhanced encoder-only model that addresses BERT’s limitations in efficiency and context length. 
It supports up to 8,192 tokens as input (compared to BERT’s 512) and employs Flash Attention, alternating local–global attention, and Rotary Positional Embeddings (RoPE) to improve speed and memory efficiency. 
Trained on 2 trillion tokens from diverse domains (natural language, code, scientific literature), ModernBERT achieves strong results on benchmarks such as GLUE, BEIR, and CodeSearchNet. 
Additionally, ModernBERT also performed quite well~\cite{glamor}, rivalling the performance of their model in consistency verification.

\section{Adapting the Neuro-Symbolic Models for Ontology Reasoning}
\label{sec:methods}
We use the dataset and follow the procedure laid out by Mücke and Scherp~\cite{glamor} and use global GLM-base (gGLM-base) and ModernBERT as baselines for our comparison, as these performed the best in their experiments. 
Based on the Manchester syntax extracted through the GlaMoR Pipeline \cite{glamor}, we will extract sets of triples as (subject, relation, object) as ontologies. 
These will then be converted into LNN-usable input.
Suppose we have the following triple in Manchester syntax: \texttt{:Alice rdf:type :human}. 
First, we convert the triple to a predicate: \texttt{human(Alice)}. 
Secondly, in the LNN, we define the predicate as: 

\texttt{lnn.add\_data('human(Alice)',Fact.TRUE))}.

Once all triples have been converted into usable input, we train the models to perform binary classification and compare the performance of the other models to LNN. 
Additionally, we will extend the LNN network by using the PB-LNN model~\cite{kbc}.
PB-LNN~\cite{kbc} augments LNN by considering paths in the ontology graph in addition to single predicates. 
Additionally, we extract path-based features in conjunction with the single-atom predicate conversion.
For LINN ~\cite{linn}, we derive ground predicates, like \texttt{human(Alice)}.
Next, we prepare logical expressions such as subclass/implication rules.
For the final input to LINN~\cite{linn}, we convert triples to predicates and include logical constraints or regularizers, enforcing that AND, OR, and NOT behave in specific ways.
For NLMs~\cite{nlm}, we format data as relational networks like this: 
First, we cast each ontology as a labelled multi-graph.
Next, the model takes sets of objects and relation tables as input, and we introduce quantifier‐type features or relational composition paths as needed.
In LTNs~\cite{ltn}, ground predicates from triples become soft truth values for relations such as \texttt{human(Alice)}. 
Furthermore, axioms are encoded as constraints in the loss, and to form an input, we use sets of ground predicates and sets of logical formulas.
For the PB-LNN model~\cite{kbc}, we contacted the authors and requested the codebases for this model. 
However, we have not received a response to date and therefore will not include the model in this paper.

\section{Experimental Apparatus}
\label{sec:experimentalapparatus}

\subsection{Datasets}
\label{sec:datasets}

We use the modified BioPortal~\cite{bioportal} dataset from~\cite{glamor}. Starting with the OWL Ontologies from the BioPortal repository, they split these into smaller, more focused, topic-specific modules. 
They then inject inconsistencies by adding axioms based on OWL anti-patterns to create both consistent and inconsistent examples; the latter are from ~\cite{anti,glamor}. 
This injection is needed since there are no ontologies that come with inconsistencies.
The new axioms are \texttt{Out Of Domain (OOD)}, \texttt{Out Of Range (OOR)} and \texttt{Cyclic Sub Class (CSC)} \cite{glamor}. 
The \texttt{Out Of Domain (OOD)} axiom describes an individual that belongs to domain p that is then assigned to another domain d, where d and p are disjoint. 
The same applies to \texttt{Out Of Range (OOR)}, replacing domain p and d with range p and d. 
The \texttt{Cyclic Sub Class (CSC)} pattern describes an inconsistency where a cycle is introduced in the subclass hierarchy, and a class becomes a subclass of itself through a chain of subclass relations. 
In total, this dataset is programmatically injected with 14 anti-patterns. 
We translate the modules into triples in Manchester syntax and filter modules by size so that they fit input constraints. 
In addition, we apply the procedure described in~\cite{glamor} to the LUBM dataset~\cite{lubm}. 
As the basis for our modified LUBM dataset, we use the Ontologies provided by the LUBM100 dataset~\cite{lubm}. 
To generate the 100 university ontology files, we use a modified version of the UBA1.7 generator \cite{uba} instead of the one provided on their website~\cite{lubm}. 
The generated ontologies each contain 43 classes and 31 properties, totalling to 74 combined entities per ontology.
As GLaMoR~\cite{glamor} limits the maximum sequence length that can be used as input, we reduce the size of these ontologies. 
We did this by replacing the modularisation described in~\cite{glamor}, removing the OAPT module entirely and inserting a module of our own that seeks to mimic the way OAPT partitions the ontologies, but instead leverages the "Departments" of the Universities to split them.
This custom module partitions each university ontology along its department structure, producing smaller ontology modules that are suitable for the token-length limit defined by GLaMoR~\cite{glamor}.
Applying this, we were able to translate the university ontologies into 2,007 consistent modules, i.e. 20.07 modules per ontology on average.
The median size of the resulting modules decreased to 25 combined entities (13 classes, 12 properties), corresponding to a 66.22\% reduction relative to the 100 ontology files we used as the basis. 
As the structure of the LUBM \cite{lubm} is homogeneous, both the ontology- and module-level standard deviation are negligible. 
These modules are then passed through the existing modification stage, which leaves us with matched, consistent and inconsistent variants.
Table~\ref{tab:datasets} shows the dataset statistics.

\begin{table}[h!]
\caption{Number of OWL classes and properties in the ontologies of the NCBO BioPortal and LUBM100, and breakdown in modules}
\label{tab:datasets}
\centering
\begin{tabular}{|c|c|c|c|c|}
\hline
\multirow{2}{*}{Ontology} & \multicolumn{4}{c|}{OWL Classes and Properties} \\ \cline{2-5} 
                          & Subrows & Median & Average & SD \\ \hline
\multirow{2}{*}{NCBO Bioportal}  & Ont.: 1054 & 295.00    & 10,039.99       & 53,620.56  \\ \cline{2-5}
                           & Mod.: 7505     & 210.00 & 1,770.57    & 11,391.92 \\ \hline
\multirow{2}{*}{LUBM100}  & Ont.: 100  & 74.00 & 74.00 & 0.00 \\ \cline{2-5}
                        & Mod.: 2007 & 25.00 & 25.00 & 0.00 \\ \hline
\end{tabular}
{Ont. = Ontologies, Mod. = Modules}
\end{table}

\subsection{Preprocessing}
\label{Prepocessing}

Before being able to use the two datasets in our models, we need to make the input usable for them. 
For the datasets, we use the output of the GLaMoR pipeline~\cite{glamor} after the ontologies have been translated and fitted into triples.
For the modified LUBM dataset and models that require graph embeddings before learning, we use the embed module provided from~\cite{glamor}, but modify it to force the fallback hash-based RDF embedding as the default over the OWL2Vec-Star~\cite{owl2vec} embedding method. 
This modification was necessary because the default OWL2Vec-Star embedding method in the embed module did not yield reliable graph embeddings for the consistent ontology modules of the modified LUBM dataset, making it unsuitable for downstream model training and evaluation.
Further preprocessing for neuro-symbolic models is described in the next section, as most of the heavy lifting is done by the GLaMoR pipeline \cite{glamor}, and we can use the resulting dataset to train our models.

\subsection{Procedure}
\label{sec:procedure}

We train the models mentioned in Section~\ref{sec:methods} and compare them to the GLMs and ModernBERT baselines from~\cite{glamor}. 
This means we have to restrict the input sequence length to match the model with the smallest input capacity. 
For the anti-patterns injected into NCBO BioPortal, we follow the ontology-module-based split and procedure presented in~\cite{glamor}, where they used a randomly sampled fraction of EID, CSC, UE, and AIO anti-patterns. 
Only a fraction of these anti-patterns is used because they occur significantly more frequently than other anti-patterns. 
The anti-patterns themselves are then injected programmatically in the modification step of the pipeline.
For the LUBM dataset, after filtering for the maximum input length of 4,096 tokens, our final, modified LUBM dataset contained 624 samples. 
To best make use of the data, we adopt an 80/10/10 split based on the ontology modules, thereby maximising the training yield to compensate for the small sample size.
The resulting splits remained approximately class-balanced, and all samples satisfied the sequence-length constraint.
The embedding process for RandomForest and SVM was simplified by replacing the OWL2Vec \cite{owl2vec} vectorisation with a deterministic graph-derived vectorisation of the ontologies.
We did this since most of the LUBM100's consistent files would fail in OWL2Vec.
During training, to ensure there are no superficial artefacts in the dataset that lead to overfitting, we run on a copy of the dataset in which the training labels were randomly shuffled across all seeds.
Every run consists of 5 of these seeds.

\subsection{Hyperparameter Optimization}
\label{sec:hyperparameteroptimization}

For the BioPortal dataset~\cite{bioportal}, we use the hyperparameter values from Mücke and Scherp~\cite{glamor}. 
Otherwise, we refer to the respective models' papers and use the recommended settings as defaults.
We manually tune these defaults for the best performance and use them as our hyperparameters. 
In case of embeddings used by the neuro-symbolic models to emulate the given logical expressions, we use the optimal amount that does not cause an out-of-memory exception.
For epochs, we tried values from 55-100 and optimised depending on when each model had its best checkpoints and whether the model needed a warm-up period at the start of training.
We tried ranges from 8 to 20 for early stopping patience and had to adjust to the prolonged warm-up epochs that models like LNN \cite{lnn} and NLM~\cite{nlm} incurred.
For the learning rate, we tried ranges from 5e-2 to 1e-4, and depending on the model, it would benefit from a lower or relatively higher learning rate.
For LNN, we let it warm up for 30 epochs at the start, as lower values resulted in more unstable training. For the learning rate, we settled on 1e-2, which yielded the best metrics. 
Early stopping was set to 30 epochs to let the model warm up, and min\_delta was set to 2e-4, as lower values would not be as effective at preventing overfitting.
For LTN, we let the model train for 55 epochs with early stopping patience of 10 and min\_delta of 1e-3. 
Epochs at 55 were chosen as training usually produced the best checkpoints at around 35- 45 epochs. 
We lowered the learning rate to 3e-4 as high values led to accuracy oscillating between epochs. 
Furthermore, to tame massive F1 score crashes between epochs, we lowered the gradient clip to 2.0 and weight decay to 1e-4.
For LINN, we trained on 80 epochs with early stopping patience at 16 and min\_delta at 1e-3, same as the NLM model.
A learning rate of 3e-4 resulted in relatively stable training over all 5 seeds, as opposed to higher values.
For NLM, we let it train for 80 epochs and set early stopping to 16 with min\_delta the same as the LNN model at 2e-4. 
Training would usually produce the best checkpoint at epochs 60-70, hence the 80 epochs. 
We settled on a learning rate of 1e-3 since higher values led to unstable training on at least one seed. 
The same instability was observed for weight decay and gradient clipping, prompting us to lower these to 1e-5 and 1.0, respectively.
For training on the modified LUBM dataset, we generally keep the already optimised hyperparameters the same.
Exceptions are the LINN model, where we tried to adjust the model size and learning parameters to fit the comparably smaller sample size, i.e., reducing the learning rate or increasing epochs and early stopping patience.
For ModernBERT \cite{mbert}, we were able to increase the batch size to 8 from 4, resulting in faster training.
The same could not be done for the GLMs from GLaMoR~\cite{glamor} as increasing batch size beyond the default would result in out-of-memory exceptions.

\arxivonly{
\subsection{Implementation}

For the GLMs, ModernBERT, RandomForest, and SVM models, we use the implementation from Mücke and Scherp~\cite{glamor} as well as use their models as is to train on the dataset splits.  
For the neuro-symbolic models, we proceeded with our implementation as follows:
We derive labels from whether \texttt{$injected\_pattern$} is present in the row of the sample.
Then, vocabularies are built from the training split only, to avoid leakage and corruption of final metrics.
Finally, the results are aggregated over 5 random seeds.
For LINNs, we used the original implementation and encoded each ontology as a sequence of triples with per-ontology local entity IDs and globally shared predicate IDs. 
We replace the default feature embedding with a custom triple embedding module to enable IRI-agnostic structural generalisation across all ontologies. 
Finally, to train the model, we use class-balanced batches, Adam optimiser with cosine decay and validation-based early stopping.
For LTNs, we used raw ontology triples directly, since the implementation presented in the original paper allowed us to do this fairly easily. 
Going forward, each ontology was encoded as a padded set of subject, predicate and object token IDs derived from a train-only vocabulary. Further, we implement an ontology embedding with a triple and set encoder and then train an LTN predicate, e.\,g. \texttt{Inconsistent(x)}, using the Real Logic binary-classification \cite{ltn} objective that maximises satisfaction of positive and negative axioms.
For LNNs, we adapted the original model from the repo to use symbolic ontology-level features extracted from raw triples. Train-only features capture graph structure, predicate co-occurrence, OWL object expression operators, and count statistics. They are then grouped into logical subrules where their outputs are combined by a final disjunction. 
Finally, we include data-aware OR initialisation, supervision on the final trainable formulas and validation-based threshold tuning in our implementation.
For NLMs, we cast each ontology as a labelled multi-graph with local entity IDs and global shared predicate channels in a similar fashion as with LINN. 
To make the model perform ontology-level classification, we added a graph-level pooling head on top of the given Logic Machine, constructed dense adjacency tensors, projected sparse predicate channels, and explicitly masked and padded entities after each logic layer to preserve the learning signal.
For further details, see our GitHub repository.
}

\subsection{Baselines}
\label{sec:baselines}

We select strong baseline models from~Mücke and Scherp~\cite{glamor} for our comparison to the neuro-symbolic models, namely ModernBERT~\cite{mbert} and the local and global variants of GLM~\cite{glm}.
Note that we do not run PRODIGY~\cite{prodigy}, unlike Mücke and Scherp, although it had the highest recall among all methods on the BioPortal dataset. 
The reason is that it achieved only 50\% accuracy on a binary classification task, just reaching chance. 
Finally, we compare to the best classical models, RandomForest and SVM, on the modified BioPortal dataset in~\cite{glamor}.

\subsection{Measures}
\label{sec:measures}

We report accuracy, precision, and recall. 
Accuracy measures how many accurate predictions the given model makes and primarily measures how well a model does in classification tasks. The recall measure shows how well a model identifies inconsistent ontologies. 
Therefore, higher recall scores indicate the model is better at detecting inconsistencies in reasoning. 
Precision is used to measure how good a model is when classifying ontologies as inconsistent, and therefore shows how likely or unlikely it is that a model will generate false positives.

\section{Results}
We evaluate our models on the BioPortal and LUBM dataset. Tables~\ref{tab:result-bioportal} and~\ref{tab:result-lubm} summarise the performance metrics. 
Model performance metrics reused from \cite{glamor} have been marked with a star* (e.\,g., Random Forest*).
We found that none of the neuro-symbolic models was able to outperform ModernBERT or the global GLM-base model~\cite{glamor} on the BioPortal dataset~\cite{glamor}. 
Out of all the neuro-symbolic models, LTN performed the best overall and was able to beat the local GLM-small model in all metrics and slightly outperformed the local GLM-base model in precision $93.71_{(1.39)}$.
Notably, among the neuro-symbolic models evaluated, the LNN achieved the highest recall score, beating the LTN, both $\ell$GLM-small and $\ell$GLM-base, and ModernBERT \cite{glamor} with a score of $93.77_{(1.08)}$.
However, it was not able to beat the previous 3rd best performer, the global GLM-base model with a recall of $\underline{94.17}_{(01.87)}$. 
Out of the four neuro-symbolic models, the model proposed by Shi \etal~\cite{linn} performed the worst overall, recording the lowest performance across all metrics.
Finally, the NLM was able to outperform the LNN in every metric (accuracy $85.37_{(1.93)}$, precision $87.96_{(3.16)}$) but recall $82.25_{(0.76)}$.

However, the neuro-symbolic models were much more time-efficient, as they were able to train and infer considerably faster than other models with comparable performance. 
Training and inference were the fastest for LTN, which completed training in 26 seconds and inferred in 7 milliseconds. 
The next fastest model to complete training was LINN, which completed the training run in 15 minutes and 57 seconds. 
Further, it completed inference in 690 milliseconds.
Next was the NLM, which finished training in 27 minutes and inference in 1 minute and 95 milliseconds, finishing only before our LNN.
The LNN finished last with a training time of 1 hour, 44 minutes and 39 seconds. 
Inference was done after 16 seconds.
Note that the LNN model~\cite{lnn} is supported only on the CPU, while all other neuro-symbolic networks were evaluated on a GPU. While overall the neuro-symbolic models were more time-efficient, the difference in hardware naturally affects the direct comparability between the LNN and the other neuro-symbolic networks.

Furthermore, we look at how many samples the slowest neuro-symbolic model was able to compute per millisecond versus the fastest non-neuro-symbolic model on the BioPortal dataset.
Here, the slowest neuro-symbolic model, the LNN model, was able to compute roughly 
$0.73$ per second
while the fastest GLM \cite{glamor} computed 
$0.49$ samples per second.
We can see that the LNN was able to compute 
$0.24$ more samples per second
than the fastest GLM \cite{glamor}.
The fastest neuro-symbolic model, LTN, for comparison, computed 
$320$ samples per second,
translating to a comparative speed-up by a factor of 654 (vs. GLM).

\label{sec:results}
\begin{table*}[htbp]
        \small
        \centering
        \caption{Model performances on the BioPortal. 
        The best result achieved per machine learning model for each metric is displayed in bold, the second best in italics, and the third best is underlined. 
        For each metric, the mean average over five runs is reported, with the standard deviation next to it in subscript.
        Both training and inference time are reported as average values across the five runs.
        Results marked with * are from~\cite{glamor}.
        Note that inference is performed on the ontology modules, both by the machine learning models as well as the classical reasoner HermiT.
        Thus, \textit{preprocessing and ontology modularisation do not affect the results}.}        
        \begin{tabular}{lccccr}
        \toprule
        Model           & Accuracy          & Precision         & Recall             & Training      & Inference \\\midrule
        Random Forest*   & $60.50_{(2.23)}$  & $61.71_{(02.49)}$ & $56.97_{(02.90)}$  & 00:00:26.34    & 0:00:00.01    \\ 
        SVM*             & $59.70_{(1.18)}$  & $61.47_{(01.52)}$ & $54.15_{(01.52)}$  & 00:00:01.56    & 0:00:00.47    \\

        \midrule
        
        ModernBERT*      & $\underline{94.27}_{(2.09)}$  & $\textit{95.82}_{(02.31)}$ & $92.65_{(02.40)}$  & 04:57:40.57    &  0:04:07.12   \\
        
        \midrule
        
        $\ell$GLM-small* & $86.47_{(0.97)}$  & $86.55_{(02.13)}$ & $86.67_{(04.13)}$  & 04:29:11.36    &  0:14:32.12   \\
        $\ell$GLM-base*  & $91.26_{(0.97)}$  & $93.27_{(02.18)}$ & $89.46_{(01.12)}$  & 04:27:56.27    &  0:16:53.06   \\
        gGLM-small*      & $\textit{94.80}_{(0.43)}$  & $\underline{95.28}_{(01.18)}$ & $\textbf{94.68}_{(01.07)}$  & 05:45:48.10    &  0:15:30.32   \\
        gGLM-base*       & $\textbf{95.13}_{(1.10)}$  & $\textbf{96.10}_{(01.97)}$ & $\textit{94.17}_{(01.87)}$  & 04:28:15.21    &  0:17:51.30   \\
        \midrule
        LNN & $81.96_{(2.82)}$ & $76.18_{(3.58)}$ & $\underline{93.77}_{(1.08)}$ & 02:53:37.60 & 00:00:17.67 \\
        LINN & $70.11_{(1.92)}$ & $70.20_{(1.42)}$ & $70.38_{(4.80)}$ & 00:15:57.16 & 00:00:00.69 \\
        LTN & $90.54_{(0.46)}$ & $93.71_{(1.39)}$ & $87.06_{(1.54)}$ & 00:00:26.61 & 00:00:00.07 \\
        NLM  & $85.37_{(1.93)}$ & $87.96_{(3.16)}$ & $82.25_{(0.76)}$ & 00:27:00.11 & 00:00:01.95 \\

\toprule
        
        HermiT*          & 100               & 100               & 100               &     ---        & 122:24:32.42  \\
        \bottomrule
        
        \end{tabular}
        
        \label{tab:result-bioportal}
\end{table*}

\begin{table*}[htbp!]
        \small
        \centering
        \caption{Model performances on the LUBM dataset.}
        \begin{tabular}{lccccr}
        \toprule
        Model           & Accuracy          & Precision         & Recall             & Training      & Inference \\\midrule
        Random Forest & $14.37_{(0.63)}$ & $10.36_{(0.36)}$ & $15.94_{(0.70)}$ & 00:00:25.38 & 00:00:00.01 \\
        SVM & $14.08_{(0.00)}$ & $10.20_{(0.00)}$ & $15.62_{(0.00)}$ & 00:00:00.21 & 00:00:00.01 \\

        \midrule
        
        ModernBERT & $\underline{98.59}_{(1.99)}$ & $\textbf{100.00}_{(0.00)}$ & $\underline{97.44}_{(3.63)}$ & 00:39:17.00 & 00:00:09.80 \\
        
        \midrule
        
        $\ell$GLM-small & $79.81_{(11.35)}$ & $\underline{91.11}_{(4.44)}$ & $69.23_{(18.25)}$ & 01:38:56.29 & 00:00:11.16 \\
        $\ell$GLM-base & ${96.24}_{(3.51)}$ & $\textbf{100.00}_{(0.00)}$ & ${93.16}_{(6.40)}$. & 04:55:50.22 & 00:00:19.14 \\
        gGLM-small & $\textbf{100.00}_{(0.00)}$ & $\textbf{100.00}_{(0.00)}$ & $\textbf{100.00}_{(0.00)}$ & 00:56:19.55 & 00:00:10.95 \\
        gGLM-base & $\textbf{100.00}_{(0.00)}$ & $\textbf{100.00}_{(0.00)}$ & $\textbf{100.00}_{(0.00)}$ & 00:53:41.94 & 00:00:18.78 \\
    \midrule

        LNN & $95.77_{(0.00)}$ & $\textit{92.86}_{(0.00)}$ & $\textbf{100.00}_{(0.00)}$ & 00:12:05.52 & 00:00:00.91 \\
        LINN & $54.75_{(5.55)}$ & $57.21_{(3.15)}$ & $57.69_{(29.06)}$ & 00:01:55.67 & 00:00:00.15 \\
        LTN & $\textit{99.72}_{(0.56)}$ & $\textbf{100.00}_{(0.00)}$ & $\textit{99.49}_{(1.03)}$ & 00:00:06.56 & 00:00:00.04 \\
        NLM & $76.06_{(0.00)}$ & ${72.00}_{(0.00)}$ & $92.31_{(0.00)}$ & 00:01:03.91 & 00:00:00.20 \\

        \toprule
        HermiT          & 100               & 100               & 100               &     ---        &   \\
        \bottomrule
        \end{tabular} 
        \label{tab:result-lubm}
    \end{table*}
    
For our LUBM100 dataset, the best-performing models overall were gGLM-base and gGLM-small, recording a perfect score in every metric. 
Next is LTN which achieved near perfect accuracy ${99.72}_{(0.56)}$, perfect precision ${100.00}_{(0.00)}$ and again near perfect recall ${99.49}_{(1.03)}$.
ModernBERT also achieved perfect precision ${100.00}_{(0.00)}$, and very high scores only slightly lower than LTN in accuracy ${98.59}_{(1.99)}$ and recall ${97.44}_{(3.63)}$.
Another model that achieved a perfect score in a metric was the $\ell$GLM-base model, which achieved perfect precision as well ${100.00}_{(0.00)}$. 
Further, $\ell$GLM-base was able to achieve an accuracy score of ${96.24}_{(3.51)}$ and a recall score of ${93.16}_{(6.40)}$.
The $\ell$GLM-small variant, however, was not able to replicate such high scores for every category.
A precision of ${91.11}_{(4.44)}$ means it is the third best in that category; however, both accuracy $79.81_{(11.35)}$ and recall $69.23_{(18.25)}$ scores lag way behind the other GLMs.
Next, both our LNN and NLM models converged to the same metrics every run.
However, the LNN model performed far better and achieved a perfect recall score of ${100.00}_{(0.00)}$.
Furthermore, it achieved a competitive accuracy score of ${95.77}_{(0.00)}$ and precision score of ${92.86}_{(0.00)}$, which makes it the second-best performer in that category.
The NLM model only produced middling scores in accuracy and precision while performing way better in the recall metric, producing a score of $92.31_{(0.00)}$.
The LINN model performed noticeably worse in comparison to their performance on the modified BioPortal dataset.
All metrics produced by that model were close to 50 and had a relatively high standard deviation for each metric, reaching a peak of {(29.06)} for recall.
Other models that performed relatively low in comparison to the recorded metrics on the modified BioPortal dataset \cite{glamor} are the linear models in Random Forest and SVM. 
Both models produced scores below 20 in all categories.

The trend of neuro-symbolic models being clearly faster to train and infer in comparison to their GLM and ModernBERT counterparts continues, and our slowest neuro-symbolic model, LNN, was able to complete training and inference in about 12 minutes, whereas ModernBERT, the fastest non-neuro-symbolic model, only completed these in just above 39 minutes. 
Calculating samples per millisecond for both, we get 
$0.0086$ samples per second
by the LNN versus ModernBERT's 
$0.00027$, 
a speed up by a factor of approximately 3.3.
To highlight this even further, the fastest neuro-symbolic model, LTN, was able to complete training and inference within 7 seconds.
This effectively translates into 
$0.089$ samples per second
for the LTN, meaning the LTN is able to compute roughly 342 times as many samples per millisecond as ModernBERT.

\section{Discussion}

\arxivonly{In this section, we will discuss the key insights of our results, various threats to their validity, and what future work that builds on these insights should investigate.}
\subsection{Key Insights}
\label{keyI}
LNNs and the other neuro-symbolic models have advantages such as interpretability and soundness for reasoning tasks, yet in our experiment, the ``biggest win'' for these models was the time efficiency compared to the times set by the models evaluated by Mücke and Scherp~\cite{glamor}.
The LTN was clearly the fastest among the neuro-symbolic models.
Overall, all logical neural networks easily outpace all the other models, with comparable recorded metrics, by a large factor.
On the much smaller modified LUBM dataset, most neuro-symbolic models performed much better than on the modified BioPortal dataset.
For the LUBM dataset, both our LTN and LNN models achieved scores that matched or exceeded those of the GLMs in several categories. Of particular note, the LNN attained perfect recall, while the LTN achieved a near-perfect score on the same metric.
Further perfect scores were achieved by the LTN model in precision, where the $\ell$GLM-base model as well as both gGLM models (gGLM-base and gGLM-small) were also able to achieve a perfect score.

For ontology consistency verification on small datasets such as the one used here, these findings suggest that the LTN offers a practical advantage: 
Training completes in under 10 seconds, compared to close to an hour for the non-neuro-symbolic models, without sacrificing predictive performance and thereby alleviating the rather substantial time and resource burden associated with alternative approaches.
However, a caveat to this might be that the reason for these high scores might be the much smaller sample size of the dataset, which represents a relative reduction of sample rows by about 92\%.
Further, since the dataset is a synthetic, generated dataset \cite{lubm} usually used for measuring runtime in graph databases, not classification tasks, the samples we were left with might have been more similar to each other in nature than the samples from the BioPortal Dataset \cite{bioportal}.
For reference, a single university contains several departments, which themselves contain a set of classes and properties which are the same for every department \cite{lubm}.
As opposed to the BioPortal dataset, where classes and properties vary broadly across all the ontologies~\cite{bioportal}.
This could be one of the reasons why the linear models failed by a large margin.
Where the linear models rely on flat feature vectors, they must learn the relational patterns of the logical formulae by correlation in the feature space \cite{lr} \cite{svm}. 
With only 624 sample rows, the training signal may have been drowned in noise, and hence, the training collapses.
However, another, more likely explanation might be that since the original OWL2Vec-Star embedding method \cite{owl2vec} was replaced by a fallback hash-based embedding method, critical semantics are lost, and training thus fails.
In contrast to the original OWL2Vec-Star pipeline, which involved stochastic walk/document generation and Word2Vec-based training \cite{owl2vec}, the fallback method is practically deterministic and introduces no explicit randomness.
A similar observation can be made for LINN, where each logical module (i.\,e., AND, OR, NOT) is a small learnable neural network.
As there is no truth table for these modules, they must discover the logical behaviour from the small dataset, being guided only by soft regularizers, as opposed to either Łukasiewicz logic in LTN \cite{ltn}, weighted Łukasiewicz-esque gates in LNN \cite{lnn}, or NLM \cite{nlm} with its graph-based relational reasoning structure.
The gradients during training might've been either too weak or too inconsistent to form the modules into actual, proper logic gates, and so the network that was assembled behaves randomly. 
Further, the cause for the standard deviation of 0.00 for both the NLM and LNN models on this dataset is probably caused by the evaluation and test splits being small compared to the splits of the modified BioPortal dataset \cite{glamor}, containing fewer than 80 sample rows for each, versus about 1,250 rows.

\subsection{Threats to Validity}
The main challenge of this work is, like in~\cite{glamor}, the unavailability of inconsistent ontologies. 
This becomes particularly important when working with the LUBM dataset~\cite{lubm}, as the proposed solution by Mücke and Scherp~\cite{glamor} depends on a variety of injectable anti-patterns to programmatically introduce inconsistencies into the dataset.
The LUBM~\cite{lubm} dataset did not allow for any inconsistencies to be injected, as it is homogeneous and consistent by design.
Only after manually building and adding pre-seed axioms to select department modules were we able to inject inconsistencies.
We do this because extracted department modules from the LUBM \cite{lubm} ontologies are mostly ABox instance data, meaning that many TBox-level requisites for constructing anti-patterns are absent by default.
Further, to be able to use the embed module of the pipeline~\cite{glamor} with the modularised LUBM dataset, we had to switch out the default embed method with the fallback method for all ontology modules. 
This may have resulted in less semantically rich embeddings, as it could have exaggerated the problems regarding embeddings previously captured by Mücke and Scherp~\cite{glamor}, including the mean-pooling of the embeddings, which stripped some of the semantic structure needed to detect inconsistencies.
Thus, we saw the linear model's performance on the LUBM dataset collapse catastrophically.

To keep our results comparable to Mücke and Scherp~\cite{glamor}, we limited our input for the models to stay below the length limit of 4,096 tokens.
As a result, we limited the size of our modified LUBM dataset, dropping more than 1,400 sample rows to meet this limitation.
This could be one of the reasons our neuro-symbolic learners were not able to match the metrics of the GLMs and ModernBERT\cite{glamor}. 
We can also attribute this to the catastrophic collapse of training for the LINN model on the smaller dataset, for reasons discussed in the section above \ref{keyI}.
LNN is by far the slowest model of all the neuro-symbolic models discussed in this paper; it is also the only model to run on CPU instead of GPU, unlike the other models.
Different versions of the LNN architecture that use GPU for training and inference do exist; however, for the sake of comparability, we restricted ourselves to an implementation that stays as faithful as possible to the LNN paper~\cite{lnn}.

\subsection{Future Work and Impact}
Our work already demonstrates how neuro-symbolic models can be useful for verifying ontology consistency in environments with limited computational power and time.
However, for LNN~\cite{lnn}, the model only supports training and inference on the CPU instead of optionally supporting GPU.
Training and inference time would improve if they were done on the GPU, so further experiments should investigate training and inference times on GPUs.
Future work should also investigate whether increasing the token limit, which is necessary for the modified T5 in GLM, further improves performance for the neuro-symbolic models.
As this limitation left us with a reduced LUBM100 dataset, this could also alleviate the problem of somewhat inflated performance metrics for all models, as reported in Table 3, and the collapse of training for the LINN model.

\section{Conclusion}
We compare graph language models and other deep learners adapted for ontology consistency verification to neuro-symbolic models and report the observed metrics. 
Additionally, we also adapt the pipeline developed by Mücke and Scherp~\cite{glamor} to create inconsistencies in the synthetic and consistent LUBM \cite{lubm} dataset.
This was needed since there are no ontologies that come with inconsistencies.
We train and evaluate selected neuro-symbolic models on the modified NCBO BioPortal, and compare them against the metrics reported in~\cite{glamor}.
Furthermore, we do the same for all models on our own modified LUBM dataset and report our findings. 
These findings indicate that while none of the neuro-symbolic learners might outright beat the GLMs or ModernBERT \cite{glamor} on the BioPortal dataset, they complete training and inference in significantly less time.
Moreover, for our own modified LUBM dataset, which is much smaller and less TBox- and ABox-rich~\cite{lubm} than its NCBO BioPortal \cite{bioportal} counterpart, both the LNN model and LTN model either outperformed or matched their non‑neuro‑symbolic baselines across the evaluated metrics, and achieved perfect scores on several measures, while simultaneously requiring significantly reduced training and inference times.
We can attribute this speedup to the specialised network architecture of these models that aims to mimic the logical formulae instead of relying on a general-purpose network that must learn to emulate logical operands and operations implicitly from the datasets without any built-in compositional bias.
Our results highlight neuro-symbolic models' efficiency in environments where computational resources and time are limited. 

\bibliographystyle{ieeetr}
\bibliography{references-short}

@inproceedings{glm,
  author       = {Moritz Plenz and
                  Anette Frank},
  no_editor       = {Lun{-}Wei Ku and
                  Andre Martins and
                  Vivek Srikumar},
  title        = {Graph Language Models},
  booktitle    = {ACL},
  no_pages        = {4477--4494},
  publisher    = {ACL},
  year         = {2024},
  no_url          = {https://doi.org/10.18653/v1/2024.acl-long.245},
  doi          = {10.18653/V1/2024.ACL-LONG.245},
  bibsource    = {dblp computer science bibliography, https://dblp.org}
}

@article{lnn,
  author       = {Ryan Riegel and
                  Alexander G. Gray and
                  Francois P. S. Luus and
                  Naweed Khan and
                  Ndivhuwo Makondo and
                  Ismail Yunus Akhalwaya and
                  Haifeng Qian and
                  Ronald Fagin and
                  Francisco Barahona and
                  Udit Sharma and
                  Shajith Ikbal and
                  Hima Karanam and
                  Sumit Neelam and
                  Ankita Likhyani and
                  Santosh K. Srivastava},
  title        = {Logical Neural Networks},
  journal      = {CoRR},
  volume       = {abs/2006.13155},
  year         = {2020},
  url          = {https://arxiv.org/abs/2006.13155},
  eprinttype    = {arXiv},
  eprint       = {2006.13155},
  bibsource    = {dblp computer science bibliography, https://dblp.org}
}

@article{reasoning,
  author       = {Ronald Fagin and
                  Ryan Riegel and
                  Alexander G. Gray},
  title        = {Foundations of Reasoning with Uncertainty via Real-valued Logics},
  journal      = {CoRR},
  volume       = {abs/2008.02429},
  year         = {2020},
  url          = {https://arxiv.org/abs/2008.02429},
  eprinttype    = {arXiv},
  eprint       = {2008.02429},
  bibsource    = {dblp computer science bibliography, https://dblp.org}
}

@inproceedings{kbc,
  author       = {Prithviraj Sen and
                  Breno W. S. R. de Carvalho and
                  Ibrahim Abdelaziz and
                  Pavan Kapanipathi and
                  Salim Roukos and
                  Alexander G. Gray},
  no_editor       = {Yoav Goldberg and
                  Zornitsa Kozareva and
                  Yue Zhang},
  title        = {Logical Neural Networks for Knowledge Base Completion with Embeddings
                  {\&} Rules},
  booktitle    = {EMNLP},
  pages        = {3863--3875},
  publisher    = {Association for Computational Linguistics},
  year         = {2022},
  url          = {https://doi.org/10.18653/v1/2022.emnlp-main.255},
  no_doi          = {10.18653/V1/2022.EMNLP-MAIN.255},
  bibsource    = {dblp computer science bibliography, https://dblp.org},
}

@inproceedings{pdm,
  author       = {Songtao Lu and
                  Naweed Khan and
                  Ismail Yunus Akhalwaya and
                  Ryan Riegel and
                  Lior Horesh and
                  Alexander G. Gray},
  title        = {Training Logical Neural Networks by Primal-Dual Methods for Neuro-Symbolic
                  Reasoning},
  booktitle    = {ICASSP},
  pages        = {5559--5563},
  publisher    = {{IEEE}},
  year         = {2021},
  url          = {https://doi.org/10.1109/ICASSP39728.2021.9415044},
  no_doi          = {10.1109/ICASSP39728.2021.9415044},
  bibsource    = {dblp computer science bibliography, https://dblp.org},
}

@article{glamor,
  author       = {Justin M{\"{u}}cke and
                  Ansgar Scherp},
  title        = {GLaMoR: Consistency Checking of {OWL} Ontologies using Graph Language
                  Models},
  journal      = {CoRR},
  volume       = {abs/2504.19023},
  year         = {2025},
  url          = {https://doi.org/10.48550/arXiv.2504.19023},
  doi          = {10.48550/ARXIV.2504.19023},
  eprinttype    = {arXiv},
  eprint       = {2504.19023},
  bibsource    = {dblp computer science bibliography, https://dblp.org}
}

@inproceedings{intro_owl,
  author       = {Grigoris Antoniou and
                  Enrico Franconi and
                  Frank van Harmelen},
  editor       = {Norbert Eisinger and
                  Jan Maluszynski},
  title        = {Introduction to Semantic Web Ontology Languages},
  booktitle    = {Reasoning Web},
  volume       = {3564},
  pages        = {1--21},
  publisher    = {Springer},
  year         = {2005},
  url          = {https://doi.org/10.1007/11526988\_1},
  doi          = {10.1007/11526988\_1},
  bibsource    = {dblp computer science bibliography, https://dblp.org},
}

@misc{owl2vec,
      title={OWL2Vec*: Embedding of OWL Ontologies}, 
      author={Jiaoyan Chen and Pan Hu and Ernesto Jimenez-Ruiz and Ole Magnus Holter and Denvar Antonyrajah and Ian Horrocks},
      year={2021},
      eprint={2009.14654},
      archivePrefix={arXiv},
      primaryClass={cs.AI},
      url={https://arxiv.org/abs/2009.14654, https://github.com/KRR-Oxford/OWL2Vec-Star}, 
}

@misc{svm,
    title = {Support Vector Machine},
    note = {\url{https://www.ibm.com/think/topics/support-vector-machine}},
    author={IBM Research, Eda Kavlakoglu},
    year = {2026},
    key = {svm},
    note = {123}
}

@misc{lr,
    title = {Logistic Regression},
    author = {IBM, Fangfang Lee},
    year = {2026},
    note = {\url{https://www.ibm.com/think/topics/logistic-regression}},
    key = {lr},
    note = {123}
}

@misc{prodigy,
      title={PRODIGY: Enabling In-context Learning Over Graphs}, 
      author={Qian Huang and Hongyu Ren and Peng Chen and Gregor Kržmanc and Daniel Zeng and Percy Liang and Jure Leskovec},
      year={2023},
      eprint={2305.12600},
      archivePrefix={arXiv},
      primaryClass={cs.LG},
      url={https://arxiv.org/abs/2305.12600}, 
}

@article{nln,
  author       = {Shaoyun Shi and
                  Hanxiong Chen and
                  Min Zhang and
                  Yongfeng Zhang},
  title        = {Neural Logic Networks},
  journal      = {CoRR},
  volume       = {abs/1910.08629},
  year         = {2019},
  url          = {http://arxiv.org/abs/1910.08629},
  eprinttype    = {arXiv},
  eprint       = {1910.08629},
  bibsource    = {dblp computer science bibliography, https://dblp.org}
}

@article{linn,
  author       = {Shaoyun Shi and
                  Hanxiong Chen and
                  Weizhi Ma and
                  Jiaxin Mao and
                  Min Zhang and
                  Yongfeng Zhang},
  title        = {Neural Logic Reasoning},
  journal      = {CoRR},
  volume       = {abs/2008.09514},
  year         = {2020},
  url          = {https://arxiv.org/abs/2008.09514},
  eprinttype    = {arXiv},
  eprint       = {2008.09514},
  bibsource    = {dblp computer science bibliography, https://dblp.org}
}

@inproceedings{nlm,
  author       = {Honghua Dong and
                  Jiayuan Mao and
                  Tian Lin and
                  Chong Wang and
                  Lihong Li and
                  Denny Zhou},
  title        = {Neural Logic Machines},
  booktitle    = {ICLR,
                  New Orleans, LA, USA, May 6-9, 2019},
  publisher    = {OpenReview.net},
  year         = {2019},
  url          = {https://openreview.net/forum?id=B1xY-hRctX},
  bibsource    = {dblp computer science bibliography, https://dblp.org},
}

@article{ltn,
      title={Logic Tensor Networks: Deep Learning and Logical Reasoning from Data and Knowledge}, 
      author={Luciano Serafini and Artur d'Avila Garcez},
      year={2016},
      volume={abs/1606.04422},
      journal={CoRR},
      primaryClass={cs.AI},
      url={https://arxiv.org/abs/1606.04422}, 
}

@article{anti,
    author = {Corcho, Oscar and Roussey, Catherine and Vilches-Blázquez, Luis M.},
    year = {2009},
    journal = {CoRR},
    month = {01},
    title = {Catalogue of Anti-Patterns for formal Ontology debugging}
}

@inproceedings{mbert,
  author       = {Benjamin Warner and
                  Antoine Chaffin and
                  Benjamin Clavi{\'{e}} and
                  Orion Weller and
                  Oskar Hallstr{\"{o}}m and {others}},
  no_editor       = {Wanxiang Che and
                  Joyce Nabende and
                  Ekaterina Shutova and
                  Mohammad Taher Pilehvar},
  title        = {{A} Modern Bidirectional Encoder
                  for Fast, Memory Efficient, and Long Context Finetuning and Inference},
  booktitle    = {ACL},
  no_pages        = {2526--2547},
  publisher    = {ACL},
  year         = {2025},
  url          = {https://aclanthology.org/2025.acl-long.127/},
  bibsource    = {dblp computer science bibliography, https://dblp.org},
}

@misc{rdf,
  author = {{W3C}},
  title = {Resource Description Framework (RDF) Overview},
  url = {https://www.w3.org/RDF/Overview.html},
  year = {2025},
  note = {Accessed: October 2025}
}

@misc{rdfs,
  author = {semantisches-web.net},
  title = {{RDF} Schema ({RDFS})},
  year = {2009},
  url = {https://semantisches-web.net/technologien/rdf-schema-rdfs/},
  note = {Accessed: October 2025}
}

@misc{ontology-handbook,
  author = {Fraunhofer SCAI SEM-Group},
  title = {Ontology Handbook},
  year = {2009},
  note = {\url{https://ontologyhandbook.bio.scai.fraunhofer.de/}, Accessed: May 2026}
}

@misc{kkt,
    key = {kktp},
    note = {Accessed: April 2026},
    url = {https://en.wikipedia.org/wiki/Karush%E2%80%93Kuhn%E2%80%93Tucker_conditions},
    title = {{Karush-Kuhn-Tucker} points},
    author = {Wikipedia.org},
    year = {2026}
}

@misc{uba,
    key = {uba},
    note = {\url{https://github.com/rvesse/lubm-uba/tree/improved}, Accessed: May 2026},
    url = {https://github.com/rvesse/lubm-uba/tree/improved},
    title = {Modified {UBA}},
    author = {Rob Vesse},
    year = {2026}
}

@inbook{owa,
author="Keet, C. Maria",
editor="Dubitzky, Werner
and Wolkenhauer, Olaf
and Cho, Kwang-Hyun
and Yokota, Hiroki",
title="Open World Assumption",
booktitle="Encyclopedia of Systems Biology",
year="2013",
publisher="Springer",
address="In: Encyclopedia of Systems Biology",
pages="1567--1567",
isbn="978-1-4419-9863-7",
doi="10.1007/978-1-4419-9863-7_734",
url="https://doi.org/10.1007/978-1-4419-9863-7_734"
}

@misc{lubm,
  author = {{Lehigh University}},
  title  = {Lehigh University Benchmark ({LUBM})},
  year = {2025},
  url = {https://swat.cse.lehigh.edu/projects/lubm/},
  note = {\url{https://swat.cse.lehigh.edu/projects/lubm/}, Accessed: October 2025}
}

@article{hermit,
  author       = {Birte Glimm and
                  Ian Horrocks and
                  Boris Motik and
                  Giorgos Stoilos and
                  Zhe Wang},
  title        = {HermiT: An {OWL} 2 Reasoner},
  journal      = {J. Autom. Reason.},
  volume       = {53},
  number       = {3},
  no_pages        = {245--269},
  year         = {2014},
  url          = {https://doi.org/10.1007/s10817-014-9305-1},
  doi          = {10.1007/S10817-014-9305-1},
  bibsource    = {dblp computer science bibliography, https://dblp.org}
}

@misc{RNN,
  author = {{DeepGraphLearning Group}},
  title = {{RNN}Logic Repository},
  year = {2025},
  url = {https://github.com/DeepGraphLearning/RNNLogic},
  note = {\url{https://github.com/DeepGraphLearning/RNNLogic}, Accessed: October 2025}
}

@misc{kinship,
  author = {{VLyb Dataset Maintainers}},
  title = {Kinship Dataset on Hugging Face},
  year = {2025},
  url = {https://huggingface.co/datasets/VLyb/Kinship},
  note = {Accessed: October 2025}
}

@misc{umls,
  author = {{U.S. National Library of Medicine}},
  title = {Unified Medical Language System (UMLS)},
  year = {2025},
  url = {https://www.nlm.nih.gov/research/umls/index.html},
  note = {Accessed: October 2025}
}

@article{owl_reasoning,
  author       = {Nicolas Matentzoglu and
                  Bijan Parsia and
                  Uli Sattler},
  title        = {{OWL} Reasoning: Subsumption Test Hardness and Modularity},
  journal      = {J. Autom. Reason.},
  volume       = {60},
  number       = {4},
  pages        = {385--419},
  year         = {2018},
  url          = {https://doi.org/10.1007/s10817-017-9414-8},
  doi          = {10.1007/S10817-017-9414-8},
  bibsource    = {dblp computer science bibliography, https://dblp.org}
}

@inproceedings{owl_reasoning_large,
  author       = {Raghava Mutharaju},
  no_editor       = {Philippe Cudr{\'{e}}{-}Mauroux and
                  Jeff Heflin and
                  Evren Sirin and
                  Tania Tudorache and
                  J{\'{e}}r{\^{o}}me Euzenat and
                  Manfred Hauswirth and
                  Josiane Xavier Parreira and
                  Jim Hendler and
                  Guus Schreiber and
                  Abraham Bernstein and
                  Eva Blomqvist},
  title        = {Very Large Scale {OWL} Reasoning through Distributed Computation},
  booktitle    = {{ISWC}},
  volume       = {7650},
  pages        = {407--414},
  publisher    = {Springer},
  year         = {2012},
  url          = {https://doi.org/10.1007/978-3-642-35173-0\_30},
  doi          = {10.1007/978-3-642-35173-0\_30},
  bibsource    = {dblp computer science bibliography, https://dblp.org},
}

@article{bioportal,
  author       = {Patricia L. Whetzel and
                  Natalya Fridman Noy and
                  Nigam H. Shah and
                  Paul R. Alexander and
                  Csongor Nyulas and
                  Tania Tudorache and
                  Mark A. Musen},
  title        = {BioPortal: enhanced functionality via new Web services from the National
                  Center for Biomedical Ontology to access and use ontologies in software
                  applications},
  journal      = {Nucleic Acids Res.},
  volume       = {39},
  number       = {Web-Server-Issue},
  pages        = {541--545},
  year         = {2011},
  url          = {https://doi.org/10.1093/nar/gkr469},
  doi          = {10.1093/NAR/GKR469},
  bibsource    = {dblp computer science bibliography, https://dblp.org}
}
\end{document}